\documentclass{article}

\PassOptionsToPackage{numbers,compress}{natbib}
\usepackage[final,sglblindworkshop]{neurips_2026}
\workshoptitle{Diffusion Language Models (DiffuLM)}

\usepackage[utf8]{inputenc}
\usepackage[T1]{fontenc}
\usepackage{hyperref}
\usepackage{url}
\usepackage{booktabs}
\usepackage{amsfonts}
\usepackage{amsmath}
\usepackage{nicefrac}
\usepackage{microtype}
\usepackage{xspace}
\usepackage{graphicx}
\usepackage{float}%
\usepackage{xcolor}%

\newcommand{\Nprompts}{200\xspace}
\newcommand{\Ntokens}{25,600\xspace}
\newcommand{\Nlayers}{32\xspace}
\newcommand{\Nruns}{9\xspace}
\newcommand{\Ntotaltok}{10,688\xspace}
\newcommand{\Nblock}{32\xspace}
\newcommand{\Ntau}{0.90\xspace}
\newcommand{\Ngenlen}{128\xspace}
\newcommand{\Ntaskacc}{0.820\xspace}
\newcommand{\rhoDone}{0.303\xspace}

\newcommand{\rhoDwell}{+0.610\xspace}
\newcommand{\entLoss}{81\%\xspace}
\newcommand{\diLoss}{4\%\xspace}
\newcommand{\rawentropy}{+0.515\xspace}
\newcommand{\rawconfidence}{-0.506\xspace}
\newcommand{\rawmargin}{-0.500\xspace}
\newcommand{\rawdi}{-0.213\xspace}
\newcommand{\rawUblock}{+0.090\xspace}
\newcommand{\rawcprior}{+0.101\xspace}
\newcommand{\rawdwell}{+0.610\xspace}
\newcommand{\resentropy}{+0.098\xspace}
\newcommand{\resconfidence}{-0.100\xspace}
\newcommand{\resmargin}{-0.097\xspace}
\newcommand{\resdi}{-0.203\xspace}
\newcommand{\resUblock}{+0.076\xspace}
\newcommand{\rescprior}{-0.150\xspace}
\newcommand{\nfdone}{0.94\xspace}
\newcommand{\nffinal}{0.84\xspace}

\newcommand{\overhead}{1.64\%\xspace}
\newcommand{\forwardms}{108.0\xspace}
\newcommand{\satE}{14\xspace}
\newcommand{\Npolicy}{100\xspace}

\newcommand{\pdoraclestaticrandom}{-0.176\xspace}

\newcommand{\pdoraclestaticrandomP}{<0.0001\xspace}

\newcommand{\NrUblockGain}{+0.004\xspace}

\newcommand{\covdirotateGap}{1.87\xspace}
\newcommand{\covdirotateWorst}{5.6\xspace}

\newcommand{\covrotateGap}{1.84\xspace}
\newcommand{\covrotateWorst}{2.2\xspace}
\newcommand{\ladderTok}{0.045\xspace}
\newcommand{\ladderStep}{0.017\xspace}
\newcommand{\ladderAccA}{0.820\xspace}
\newcommand{\ladderAccB}{0.822\xspace}
\newcommand{\ladderMaxDelta}{0.022\xspace}
\newcommand{\sweepNpts}{4\xspace}
\newcommand{\rhoDoneMin}{0.080\xspace}
\newcommand{\rhoDoneMax}{0.479\xspace}
\newcommand{\straddleLo}{0.261\xspace}
\newcommand{\straddleLoBlock}{16\xspace}
\newcommand{\straddleHi}{0.019\xspace}
\newcommand{\straddleHiBlock}{128\xspace}
\newcommand{\rhoWithinFirst}{0.381\xspace}
\newcommand{\rhoWithinLast}{0.278\xspace}
\newcommand{\rhoStraddleLo}{-0.281\xspace}
\newcommand{\hasDoneCoverage}{1.000\xspace}
\newcommand{\rhoWithinCanonical}{0.373\xspace}

\newcommand{\meanTps}{2.38\xspace}
\newcommand{\medianTps}{1.94\xspace}
\newcommand{\maxTps}{18.29\xspace}
\newcommand{\rhoUlow}{-0.886\xspace}
\newcommand{\rhoUhigh}{+0.302\xspace}
\newcommand{\rhoDilow}{-0.223\xspace}
\newcommand{\rhoDihigh}{+0.032\xspace}
\newcommand{\rhoEntLow}{+0.183\xspace}
\newcommand{\rhoEntHigh}{+0.705\xspace}
\newcommand{\tpsLoHi}{1.56\xspace}
\newcommand{\tpsHiLo}{2.52\xspace}
\newcommand{\rhoStepNonEos}{0.234\xspace}
\newcommand{\rhoTokNonEos}{0.365\xspace}
\newcommand{\rhoStepAllCached}{-0.215\xspace}
\newcommand{\rhoStepIntEight}{0.221\xspace}
\newcommand{\rhoStepNfFourSub}{0.211\xspace}
\newcommand{\rhoStepDomMin}{0.208\xspace}
\newcommand{\rhoStepDomMax}{0.320\xspace}
\newcommand{\EntropyCacheRho}{0.644\xspace}

\newcommand{\saNprompts}{150\xspace}
\newcommand{\saNarms}{22\xspace}

\newcommand{\sarankbfive}{-0.040\xspace}
\newcommand{\sarankbfiveCI}{[-0.072, -0.010]\xspace}

\newcommand{\sarankbfifty}{-0.194\xspace}

\newcommand{\sarefagree}{+0.602\xspace}
\newcommand{\sarefagreeCI}{[+0.560, +0.644]\xspace}

\newcommand{\sarefacc}{-0.007\xspace}
\newcommand{\sarefaccCI}{[-0.060, +0.047]\xspace}
\newcommand{\sarefaccN}{150\xspace}
\newcommand{\seedDetDiff}{1.0000\xspace}

\newcommand{\seedN}{148\xspace}
\newcommand{\frPolestarDelta}{+0.059\xspace}

\newcommand{\frNprompts}{148\xspace}

\title{Coverage, Not Ranking: Re-examining KV-Staleness Signals\\
       for Block-Diffusion Language Models}

\author{%
  \textbf{Dev Patel}$^{*1,2}$ \qquad \textbf{Krrish Bhagat}$^{*1,2}$ \qquad \textbf{Meet Purohit}$^{*1,2}$ \qquad \textbf{Shis Maheta}$^{*1,2}$\\[1.2ex]
  $^{1}$\textbf{Flowlytix AI Solutions LLP}\\
  $^{2}$R.N.G.\ Patel Institute of Technology\\
  \texttt{devp7967@gmail.com}, \texttt{krrishbhagat7201@gmail.com}\\
  \texttt{meetrajpurohit0221@gmail.com}, \texttt{shismehta77@gmail.com}\\
  $^{*}$Equal contribution. Authors are listed alphabetically by first name.
}

\begin{document}
\maketitle

\begin{abstract}
Block-diffusion language models commit KV-cache entries at block finalisation,
so the operationally relevant staleness horizon runs from a token's crossing
time to the freezing of its block. We show that the standard drift label
measured over this horizon is confounded: it grows mechanically with how long an
entry \emph{dwells} in cache before the block freezes. On LLaDA-8B-Instruct
(\Nprompts{} prompts, \Ntokens{} tokens) dwell time alone predicts
block-finalisation drift at $\rho=\rhoDwell$, better than any zero-cost signal;
projecting it out costs entropy \entLoss of its correlation
($\rawentropy\rightarrow\resentropy$) while distance-to-nearest-unresolved-token
loses \diLoss ($\rawdi\rightarrow\resdi$). We then ask whether the surviving
signal changes a caching decision, and find it does not --- but for an
instructive reason. Comparing refresh policies under an exact cache simulation,
every \emph{static-scoring} policy loses to uniform random refresh, including an
oracle with perfect knowledge of true final drift ($\pdoraclestaticrandom$,
$p\,\pdoraclestaticrandomP$), while every \emph{time-varying} policy ties it ---
even a dynamic oracle with exact per-step staleness. A replay of the refresh
schedules explains why: static scoring starves the same entries indefinitely,
and adding a staleness term to a rotation schedule more than doubles the worst
starvation gap. The binding constraint on block-diffusion KV refresh is
\emph{coverage}, not \emph{ranking}. We release the harness, \Ntotaltok{}
labelled token records with \Nlayers{}-layer drift traces, and all analysis code.
\end{abstract}

\section{Introduction}

Diffusion language models decode by iterative denoising over a masked sequence.
Because attention is bidirectional, a token's key/value representation keeps
changing after the token itself is decoded, so any KV cache in this setting is
an approximation whose error --- \emph{staleness} --- must be managed. A fast-moving
line of work builds cheap signals that predict which cached entries have gone
stale and should be recomputed~\cite{fastdllm,dkvcache,elasticcache,dtwocache,entropycache,dinfer,polestar}.
Adjacent lines of work reduce cost along other axes --- skipping query and
feed-forward computation for tokens whose posterior has converged, while still
caching their keys and values so active positions can attend to
them~\cite{surelock}; evicting cache entries~\cite{sparsedllm}; and reusing
hidden states across rollbacks~\cite{archer}.

This paper is an empirical re-examination of that programme, and it takes
\textsc{EntropyCache}~\cite{entropycache} as its substrate: their max-entropy
signal costs $O(V)$, is disclosed at $0.5\%$ of step time, and their reported
correlation with one-step KV drift is the result we replicate before extending.
We also state one overlap up front rather than in related work. Our best
surviving feature, $d_i$ (distance to the nearest still-unresolved token), is
close in spirit to \textsc{d$^2$Cache}'s certainty prior~\cite{dtwocache}, a
Gaussian-weighted density of resolved neighbours. We did not invent this feature
family. What we contribute is a controlled test of whether its contribution
survives corrections that prior work does not apply --- and, more importantly,
what happens when it is deployed.

Two findings organise the paper.

\paragraph{The label is confounded by dwell time.}
Caching decisions in Fast-dLLM-style block-wise decoders~\cite{fastdllm} take
effect at block finalisation, so the horizon that matters runs from a token's
crossing time $c_i$ to its block's freeze time $T_b$. Drift over that window
grows with the window's own length. Since mask geometry substantially determines
how long a token waits, any geometric feature inherits predictive credit that has
nothing to do with staleness. We formalise dwell time $E_i = T_b - c_i$ as a
first-class quantity, propose exposure-normalised labels, and show the confound
is larger than expected --- and that its principal victim is entropy, not geometry
(\S\ref{sec:confound}).

\paragraph{Ranking is the wrong control surface.}
A correlation with a drift label does not establish that a signal changes a
caching decision. We implement skip-or-recompute policies inside the decoder
using an exact cache simulation and measure generated text. No signal beats
uniform random refresh. But the failure is not one of signal quality: an oracle
with perfect knowledge of true final drift is among the \emph{worst} policies,
while blind round-robin with no signal at all is among the best. Replaying the
refresh schedules shows the mechanism --- static per-token scores starve the same
entries for the whole generation --- and yields the actionable statement that
coverage, not ranking, is what a refresh policy must optimise
(\S\ref{sec:policy}).

\paragraph{Contributions.}
\begin{enumerate}\itemsep2pt
\item \textbf{The dwell-time confound} (\S\ref{sec:confound}): a named, measured
      artefact in the standard block-finalisation drift label, with
      exposure-normalised labels that correct it. It applies to any method
      predicting drift over a variable-length horizon, not only to ours.
\item \textbf{Coverage over ranking} (\S\ref{sec:policy}): an end-to-end policy
      study with static/dynamic oracles and a schedule replay establishing that
      refresh scheduling, not staleness ranking, is the binding constraint.
\item \textbf{A decision-band evaluation protocol} (\S\ref{sec:band}): whole-population
      AUROC/$R^2$ systematically over-credits signals whose power sits away from
      the commit threshold; inside a real commit band entropy has no measurable
      signal while $d_i$ retains $\rho$ up to $-0.54$.
\item \textbf{An open harness and dataset}: \Ntotaltok{} token records across
      \Nruns{} runs with per-layer drift at three horizons, plus every
      configuration knob, library version and per-step timing.
\end{enumerate}

\section{Setup}
\label{sec:setup}

\paragraph{Decoder and model.}
We use Fast-dLLM-style block-wise threshold decoding~\cite{fastdllm} on
LLaDA-8B-Instruct~\cite{llada}: the response is split into blocks of
\Nblock{} tokens; at each denoising step every masked position in the active
block whose max-softmax confidence exceeds $\tau=\Ntau$ is committed, and the
block is finalised when no masked position remains. Generation length is
\Ngenlen{}. Prompts are \Nprompts{} items balanced across four domains ---
GSM8K, MBPP, ARC-Challenge and open-ended instructions --- chosen so that
high-confidence and low-confidence generation both populate the commit band.
Task accuracy is \Ntaskacc{}, so drift is measured on a working decoder rather
than a degenerate one.

\paragraph{Ground-truth drift.}
Following \textsc{EntropyCache}, the label is the cosine distance between value
vectors at two denoising steps, averaged over all \Nlayers{} layers, logged at
three horizons. A forward pass $f$ observes state $x_f$; the update after $f$
commits some positions, so $f=c_i$ is token $i$'s \emph{crossing step}; pass
$c_i{+}1$ is the first at which the token's real identity is in context, hence
the first value vector any cache would store. Then
\[
D_i^{\text{1-step}} = 1-\cos\!\big(V^{c_i+1}_i, V^{c_i+2}_i\big),
\qquad
D_i^{\text{final}} = 1-\cos\!\big(V^{c_i+1}_i, V^{T_b}_i\big),
\qquad
E_i = T_b - (c_i{+}1),
\]
with $T_b$ the first pass after every token in block $b$ has crossed.
$D^{\text{1-step}}$ is \textsc{EntropyCache}'s own target and our replication
gate; $D^{\text{final}}$ is the operational horizon.

\paragraph{Canonical label.}
All headline numbers use the all-layer mean. Layer-subset labels are reported
only as robustness (Table~\ref{tab:labels}). Layer~0's value vector is a
function of the token embedding alone, so it contributes an identical zero;
dropping it moves $\rho$ by less than $0.001$, because adding a constant to a
mean is a monotone rescaling and Spearman is invariant to it. We note that
\texttt{last\_third} would yield the highest retention of any label we
measured. We report that and keep \texttt{mean} canonical rather than adopt the
label that most flatters our weakest axis.

\paragraph{Statistics.}
Tokens within a prompt share a denoising trajectory, so they are not independent:
with \Nprompts{} prompts the conservative effective sample size is \Nprompts{},
not \Ntokens{}. All confidence intervals are prompt-clustered bootstraps; policy
comparisons use \emph{paired} per-prompt differences, which cancel the shared
prompt-difficulty term; permutation tests permute within prompt; and $q$-values
are Benjamini--Hochberg corrected across the full grid of tests run. We report
intervals rather than significance stars wherever a claim rests on an effect
size.

\begin{table}[t]
\centering\small
\caption{Spearman $\rho$ against the block-finalisation drift label
($\mathrm{cos}$, layer-mean over all \Nlayers{} layers), on the canonical run
(\Nprompts{} prompts, \Ntokens{} tokens). \emph{Raw} is the label as the field
uses it; \emph{rate} divides by dwell time $E$; \emph{residual} projects out
$E$ and $E^2$. Dwell time alone out-predicts every tier-0 signal, and entropy
retains only a fifth of its correlation once it is removed.}
\label{tab:confound}
\begin{tabular}{lccc}
\toprule
Feature & raw & rate ($D/E$) & residual \\
\midrule
dwell time $E$ & \textbf{\rawdwell} & -- & -- \\
entropy & \rawentropy & -- & \textbf{\resentropy} \\
confidence & \rawconfidence & -- & \resconfidence \\
margin & \rawmargin & -- & \resmargin \\
$d_i$ & \rawdi & -- & \textbf{\resdi} \\
certainty prior & \rawcprior & -- & \rescprior \\
$U_{\mathrm{block}}$ & \rawUblock & -- & \resUblock \\
\bottomrule
\end{tabular}
\end{table}

\begin{table}[t]
\centering
\small
\caption{Stage A. Paired per-prompt deltas against \textsc{A1-rotate} at the same refresh budget, prompt-clustered bootstrap, 150 prompts. Negative favours coverage. Pure ranking loses at every budget and the gap widens with budget; the soft hybrid ties everywhere.}
\label{tab:stagea}
\begin{tabular}{lccc}
\toprule
Budget & \textsc{A2-soft} ($\alpha{=}0.5$) & \textsc{A3-rank} ($\alpha{=}1$) & \textsc{A4-hard} \\
\midrule
0.05 & $+0.001$ {\scriptsize [-0.016, +0.018]} & $-0.040$ {\scriptsize [-0.072, -0.010]} & $-0.031$ {\scriptsize [-0.064, -0.000]} \\
0.10 & $-0.006$ {\scriptsize [-0.024, +0.013]} & $-0.080$ {\scriptsize [-0.116, -0.044]} & $-0.069$ {\scriptsize [-0.105, -0.033]} \\
0.15 & $+0.017$ {\scriptsize [-0.005, +0.040]} & $-0.105$ {\scriptsize [-0.145, -0.064]} & $-0.072$ {\scriptsize [-0.110, -0.035]} \\
0.25 & $-0.013$ {\scriptsize [-0.039, +0.013]} & $-0.193$ {\scriptsize [-0.238, -0.152]} & $-0.119$ {\scriptsize [-0.166, -0.074]} \\
0.50 & $+0.010$ {\scriptsize [-0.018, +0.038]} & $-0.194$ {\scriptsize [-0.247, -0.142]} & $-0.015$ {\scriptsize [-0.066, +0.036]} \\
\bottomrule
\end{tabular}
\end{table}

\section{The dwell-time confound}
\label{sec:confound}

\subsection{The construct}

For token $i$ crossing at $c_i$ in block $b$ finalising at $T_b$, decompose the
block-finalisation label as
\[
D_i^{\text{final}} \;=\; g(E_i) \;+\; h(\text{signal}_i) \;+\; \varepsilon_i .
\]
The first term is not a nuisance to be tolerated: it is a genuine component of
the measured quantity, because drift accumulates over the window. The
consequence is immediate and, as far as we can tell, unstated in this
literature:

\begin{quote}
\emph{Any feature correlated with $E_i$ will appear to predict $D_i^{\text{final}}$
without carrying staleness information.}
\end{quote}

Mask geometry is exactly such a feature: in a block-wise scheduler, how much of a
block is resolved is close to a restatement of how long the earliest-committed
tokens have been waiting. In the single-token-per-step regime we measure
$\rho=-1.000$ between $U_{\mathrm{block}}$ and dwell time.

\paragraph{The confound is regime-dependent, and we scope it.}
That $-1.000$ is a limit, not a description of our own runs: threshold decoding
commits \meanTps{} tokens per forward pass on average here (median \medianTps{},
up to \maxTps{}). Conditioning on realised parallelism, the confound weakens
sharply and then reverses --- $\rho(U_{\mathrm{block}}, E)$ moves from \rhoUlow{}
in the least-parallel quartile ($\le\tpsLoHi{}$ tokens/pass) to \rhoUhigh{} in the
most-parallel one ($\ge\tpsHiLo{}$); across prompts,
$\rho(\text{parallelism}, |\rho(U_{\mathrm{block}}, E)|) = -0.579$. The confound
is therefore strongest in the low-parallelism limit and should not be quoted at
$-1.000$ for systems reporting several tokens per pass.

Two things cut the other way and we state them together. $d_i$ is barely
confounded in \emph{any} regime (\rhoDilow{} to \rhoDihigh{}), so the feature
separation of \S\ref{sec:confound} is if anything cleaner at realistic
parallelism than at the limit. And entropy's raw correlation with drift
\emph{rises} with parallelism (\rhoEntLow{} to \rhoEntHigh{}), which is a scope
condition on our own critique: the case against entropy is strongest exactly
where the confound is strongest, and weakens as decoding parallelises.

We therefore add two corrected labels: a rate $D/E$, and the residual of $D$
after regressing on $E$ and $E^2$ (drift saturates, so the quadratic term is not
cosmetic --- see \S\ref{sec:horizon}).

\begin{figure}[t]
\centering
\includegraphics[width=\textwidth]{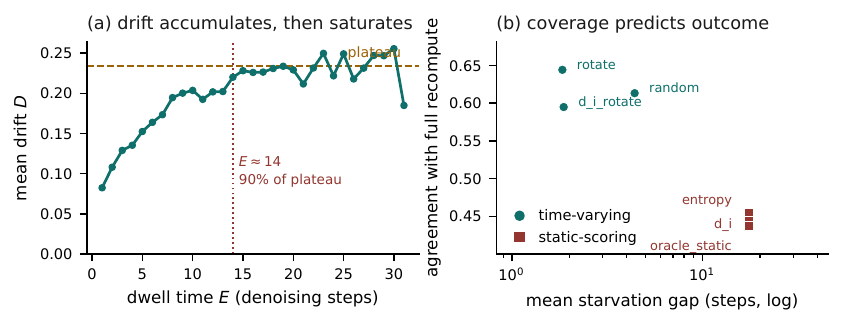}
\caption{\textbf{(a)} Drift against dwell time on the canonical run. Drift
accumulates over the window --- the confound of \S\ref{sec:confound} --- and then
plateaus, reaching $90\%$ of its asymptote by $E\approx\satE{}$ steps.
\textbf{(b)} Mean starvation gap (longest interval a cached entry goes
unrefreshed, replayed from the recorded schedules) against measured agreement,
for the policies of \S\ref{sec:policy}. The three static-scoring policies share
an identical gap profile despite carrying very different information, including
a perfect oracle, and land together at the bottom.}
\label{fig:main}
\end{figure}

\subsection{What the correction reveals}

Table~\ref{tab:confound} gives the result, and it is not the one we expected.
Dwell time alone predicts block-finalisation drift at $\rho=\rhoDwell$, better
than \emph{any} zero-cost signal including entropy. Under the residual label
entropy falls from \rawentropy{} to \resentropy{}, losing \entLoss of its
correlation, while $d_i$ moves from \rawdi{} to \resdi{}, losing \diLoss.

The working assumption in this literature is that entropy is the reliable signal
and geometry the suspect one. On the operational horizon the reverse holds:
entropy's apparent strength is largely a dwell-time measurement.
$U_{\mathrm{block}}$ is indeed contaminated ($\rho=-0.480$ with dwell time), but
$d_i$ is close to clean ($-0.114$) --- and $d_i$ carries the predictive gain.

\paragraph{Replication, stated precisely.}
\textsc{EntropyCache} report a Spearman $\rho=\EntropyCacheRho{}$ between the
max entropy of newly decoded tokens and one-step KV drift, measured per
denoising step over non-EOS steps, with per-dataset values from $0.377$
(HumanEval) to $0.616$ (GSM8K). Matching that protocol as closely as our logs
allow --- step level, EOS decodes excluded --- we obtain
$\rho=\rhoStepNonEos{}$, with per-domain values from \rhoStepDomMin{} to
\rhoStepDomMax{}. At token level the same data gives \rhoTokNonEos{}.

We therefore recover the relationship with the correct sign and comfortably
significant, but at roughly a third to a half of the reported magnitude, and our
strongest domain sits below their weakest. We report this as a \emph{partial}
replication rather than a clean one.

\emph{Quantisation does not explain the gap.} Repeating the identical protocol
on the INT8 run gives $\rho=\rhoStepIntEight{}$, against
$\rho=\rhoStepNfFourSub{}$ for NF4 restricted to the same prompts --- a
difference of about $0.01$, where closing the gap to $\EntropyCacheRho{}$ would
require roughly $0.4$. Halving the quantisation error moves the coefficient by
almost nothing, so the arithmetic precision of the value vectors is not what
separates us from their number.

What remains is the prompt mix and, more likely, unstated details of how their
drift is aggregated: correlating entropy against drift averaged over \emph{all}
cached positions rather than the newly decoded ones \emph{reverses the sign} in
our data ($\rho=\rhoStepAllCached$). The construct is therefore highly sensitive
to a choice neither paper can resolve from the other's text, and we flag it as
the most likely source of the discrepancy rather than claim to have located it.
Nor is the coefficient stable across settings:
across block lengths the one-step correlation varies \emph{non-monotonically},
from \rhoDoneMin{} to \rhoDoneMax{} (Table~\ref{tab:sweep}) --- the same
configuration dependence that leads us to retire the retention ratio in
\S\ref{sec:horizon}.

None of this bears on the paper's contribution, which does not rest on the
magnitude of the one-step correlation: the collapse we report is at block
finalisation, a horizon their paper leaves open.

\subsection{What survives the control}

Table~\ref{tab:ablation} gives the ablation ladder. The gain sits at M1$\to$M2
and nowhere else: adding $d_i$ alone lifts out-of-fold $R^2$ from $0.071$ to
$0.103$ and AUROC from $0.678$ to $0.731$, while $N(r)$ and $U_{\mathrm{block}}$
together contribute $\NrUblockGain\,R^2$.

Against prior art, the comparison is favourable in a specific and limited way. At
the block-finalisation horizon d$^2$Cache's certainty prior alone reaches
$R^2=0.001$ (AUROC $0.546$), and $d_i$ still adds on top of a model that already
contains it (P1$\to$P2). At the one-step horizon the ordering reverses: the prior
alone reaches $0.042$ against entropy's $0.004$. The honest summary is that the
two features are informative at different horizons, not that ours is better.

A residual test confirms independence: geometry explains $R^2=0.032$ of the
residual after entropy \emph{and} dwell time are both projected out, against a
permutation null centred at $-0.005$, with $p<0.001$ (0/1000 within-prompt
permutations) at every horizon.

\paragraph{Variance explained is low against a measured ceiling.}
Split-half-over-prompts reliability (Spearman--Brown corrected) caps achievable
$R^2$ at \nfdone{} one-step and \nffinal{} block-final, so the reported
$0.10$--$0.20$ is genuinely low \emph{against a reliable label} rather than
attributable to label noise. Zero-cost features rank tokens usefully and explain
little variance --- which motivates asking whether the ranking is good enough to
drive a policy at all.

\section{The commit band}
\label{sec:band}

A threshold-gated decoder commits at $\tau$. A signal's discriminative power far
from $\tau$ cannot change any commit decision, so whole-population AUROC and
$R^2$ over-credit signals whose power is concentrated away from the boundary. We
therefore evaluate inside bands around $\tau$ and sweep both the centre and the
half-width, so the result cannot be an artefact of one arbitrary window.

Inside genuine bands the two signals invert: at $\tau=0.80\pm0.05$ entropy
reaches $\rho=+0.025$ against $d_i$'s $-0.513$, and across every band tested
entropy has $|\rho|\le0.08$ while $d_i$ holds $-0.25$ to $-0.54$. The bands in
which entropy recovers ($\rho\approx0.57$) are those wide enough to span most of
the population --- the same point from the other direction, which we report
rather than drop.

\section{From prediction to policy}
\label{sec:policy}

\subsection{Bridging: why a good predictor need not be a good policy}

Sections~\ref{sec:confound}--\ref{sec:band} are a characterisation: they identify
which zero-cost features carry genuine, confound-surviving information about
drift \emph{magnitude}. This section is the consequence, and the two must be read
together, because taken separately they look contradictory --- $d_i$ survives
every correlational test, yet adding it to a refresh policy makes that policy
\emph{worse}.

There is no contradiction. Both results are explained by a single claim:
\emph{drift-magnitude ranking is the wrong target for a refresh policy, including
when the ranking is ours and including when it is perfect.} A ranking tells you
which entries are most stale; a refresh policy must decide which entries to
recompute \emph{at every step}, and a per-token score that does not change over
time converts ``least stale'' into ``never refreshed''. What follows tests that
claim directly.

\subsection{Exact cache simulation}

LLaDA is bidirectional and has no incremental cache to reuse, so we simulate one
exactly by \emph{overriding} the K and V projections: for any position the policy
skips, the freshly computed tensor is replaced with the stored value from when
that position was last refreshed. A forward hook that returns a tensor replaces
the module output, so this is substitution, not approximation --- the model sees
precisely the tensors a real cache would supply and the generated text is exactly
what a cached implementation would produce.

Accuracy effects are therefore exact. Compute savings are reported as
\emph{skip rate}, not wall-clock speedup: the simulation computes each projection
before discarding it, so a timing number from this harness would be meaningless.

\paragraph{Policies.} Two shapes. \emph{Static-scoring} policies
(\texttt{entropy}, \texttt{d\_i}, \texttt{oracle\_static}) score each token once,
at crossing time; \texttt{oracle\_static} uses true final drift, i.e.\ perfect
information about drift magnitude. \emph{Time-varying} policies
(\texttt{random}, \texttt{rotate}, \texttt{d\_i\_rotate},
\texttt{oracle\_dynamic}) re-rank every step; \texttt{rotate} is oldest-first
coverage with no staleness signal at all, and \texttt{oracle\_dynamic} re-scores
by \emph{measured} current staleness --- free inside the override hook, since the
fresh projection exists before it is discarded.

\subsection{Result: shape dominates signal}

Table~\ref{tab:policy} gives the outcome at refresh budget $0.5$ over
\Npolicy{} prompts. Every static-scoring policy loses to uniform random refresh
by $0.16$--$0.18$ agreement; every time-varying policy ties it. The contrasts
isolate the mechanism:
\begin{center}\small
\begin{tabular}{lll}
\texttt{oracle\_dynamic} $-$ \texttt{oracle\_static} & $+0.190$ & $[+0.133,+0.248]$ \\
\texttt{rotate} $-$ \texttt{oracle\_static} & $+0.207$ & $[+0.146,+0.270]$ \\
\texttt{rotate} $-$ \texttt{freeze} & $+0.234$ & $[+0.175,+0.295]$ \\
\texttt{oracle\_dynamic} $-$ \texttt{rotate} & $-0.017$ & $[-0.066,+0.031]$ \\
\texttt{d\_i\_rotate} $-$ \texttt{rotate} & $-0.049$ & $[-0.092,-0.008]$ \\
\end{tabular}
\end{center}

Three readings follow. Policy shape is worth $0.19$--$0.23$: the same perfect
information, re-scored per step instead of once, moves the result by $0.190$, and
blind round-robin with no signal beats a perfect static oracle by $0.207$.
Ranking quality is worth nothing once you rotate --- though we hold that
narrowly. Concurrent work~\cite{anon-measurement} reimplements a
\emph{measured}-staleness signal (per-head cosine between cached and recomputed
keys) and finds it ahead of rotation at the same budget by \frPolestarDelta{}
agreement over \frNprompts{} prompts --- the opposite sign to the contrast above.
The two reconcile: our oracle is scored once per step from recorded drift, theirs
recomputes the comparison every step, and the difference is exactly that
recomputation. Ranking on \emph{predicted} staleness buys nothing over rotation;
whether ranking on \emph{measured} staleness can is a question about what the
measurement costs, which that work answers and this one does not. And adding a staleness term \emph{on top of} rotation is
significantly harmful.

\subsection{The budget ladder}
\label{sec:stagea}

The result above fixes one refresh budget, and the natural objection is that
coverage wins only where refresh is plentiful. We therefore ran a pre-registered
five-budget ladder --- \saNarms{} arms over \saNprompts{} prompts, with the
comparison, primary metric and minimum reportable effect fixed in advance. The
scheduler exposes one knob $\alpha$ between pure coverage ($\alpha{=}0$, refresh
the most overdue) and pure ranking ($\alpha{=}1$, refresh the highest-scoring),
plus a hard-cap variant forcing refresh of any entry past an age threshold.

Pure ranking loses at every budget, and the loss \emph{grows} with budget:
\sarankbfive{} at $b{=}0.05$ rising to \sarankbfifty{} at $b{=}0.5$
(Table~\ref{tab:stagea}). The half-and-half hybrid ties everywhere; the hard cap
sits between. The monotonicity is the informative part, because it inverts the
intuition that motivated the ladder: if ranking merely used a weak signal, more
budget would dilute the failure. Instead more budget amplifies it --- which is
what starvation predicts, since extra budget under a static score is spent
re-refreshing entries that already rank highly, leaving the starved tail no
fresher at $b{=}0.5$ than at $b{=}0.05$.

We flag a prediction we made and did not confirm. We had reasoned that ranking
should begin to pay once the rotation period $1/b$ exceeds the window over which
drift saturates, putting a crossover near $b\approx0.07$. It does not: at
$b{=}0.05$ ranking's penalty is smaller but still present (\sarankbfive{}, CI
\sarankbfiveCI{}). We withdraw the crossover prediction rather than report the
smaller penalty as partial support. The curve rises and plateaus; it does not
cross.

\paragraph{The apparent counterexample, and why it is not one.}
\textsc{Polestar}~\cite{polestar} is the sharpest test of this claim in the
literature. Polestar-Cache identifies stale KV positions by \emph{ranking} them
on token representation drift and performs sparse targeted refreshes, and
Polestar-Commit uses sharp drift events to commit tokens early --- drift-magnitude
ranking used as the control surface, reported with strong Pareto results. Taken
at face value that is exactly what \S\ref{sec:policy} argues against.

We think the two results are consistent, and that the taxonomy is what
reconciles them. Polestar's drift is computed from each layer's \emph{current}
input hidden states, so its ranking is necessarily recomputed as decoding
proceeds; in our terms it is a \emph{time-varying} policy, not a static-scoring
one. Our measurements say time-varying policies tie blind rotation --- they do not
lose to it --- so a drift-ranked policy that re-evaluates every step is predicted
to perform well, which is what they observe. The taxonomy therefore accounts for
an independent result we did not run.

What our data adds is a specific, falsifiable caveat: it suggests the per-step
re-evaluation, not the drift ranking, is where the benefit comes from. The
prediction is that substituting a rotation schedule for Polestar's drift ranking
at a matched refresh budget would cost little. We do not run that experiment, and
we flag it as the cleanest way to falsify our claim. We also note the cadence of
their drift computation is our reading of the method rather than something their
text states explicitly; if the ranking is in fact fixed per token, our account
predicts they should lose to rotation, and that would be evidence against us.

The same reading applies to the field's direction of travel. Early accelerators
refresh on a \emph{fixed schedule} --- every $k$ iterations, irrespective of
instance --- and recent work positions itself explicitly against that baseline,
replacing it with adaptive, signal-driven decisions~\cite{elasticcache}. Our
result suggests that framing has the accounting backwards: the fixed schedule's
defining property is uniform temporal coverage, so replacing it with a ranking
risks discarding the property that made it work. dInfer's vicinity
refresh~\cite{dinfer} is consistent with this --- also a \emph{schedule}
(positional locality) rather than a ranking. Including static and dynamic oracles
is what lets us establish rather than assume the reason.

\subsection{Why the signal term hurts}

A significant negative result without a mechanism is a hole, so we measure the
quantity the account predicts. The refresh schedule is a deterministic function
of the recorded signals and crossing times, so it can be replayed exactly with no
model calls. Table~\ref{tab:coverage} reports, per cached position, the longest
interval it goes unrefreshed.

The mechanism is tail starvation. Adding $d_i$ to the rotation schedule leaves
the bulk of the distribution essentially untouched --- mean gap moves from
\covrotateGap{} to \covdirotateGap{} steps and the Gini coefficient of refresh
counts actually improves slightly --- while the \emph{worst} starvation gap more
than doubles, from \covrotateWorst{} to \covdirotateWorst{} steps
($+3.40$, $[+3.19,+3.62]$). The $d_i$ term pushes a persistently low-scoring
minority repeatedly to the back of the queue; because drift accumulates over the
gap, those tail entries are what degrade the output.

The same table explains the static policies in one stroke: \texttt{entropy},
\texttt{d\_i} and \texttt{oracle\_static} produce an \emph{identical gap
profile} --- the same mean and the same worst starvation gap to the digits shown,
differing only in how unevenly refreshes are distributed among the entries that
do get refreshed. With a fixed score and a budget below $1$, the bottom fraction
is never refreshed at all, whichever signal ranks it. For static scoring the
identity of the signal is therefore almost irrelevant to coverage, which is why
three policies with very different information content land within $0.02$
agreement of each other. Across policies, starvation gap predicts agreement at
$\rho=-0.88$ (6 policies, one inversion).

\subsection{What our primary metric cannot resolve}
\label{sec:metricrange}

Task accuracy is the metric a caching method ultimately has to move, and the one
we pre-registered as primary. On the ladder it resolves nothing, and the reason
matters more than the null. At \sarefaccN{} prompts, full recomputation and a
total cache freeze differ by \sarefacc{} in task accuracy, CI \sarefaccCI{}. The
interval contains zero and its entire width is smaller than the effect any
policy comparison would need. Refreshing every entry at every step and
refreshing none are not distinguishable on this metric at this sample size, so
any policy ranking computed from it would describe the metric rather than the
policies, and we decline to report one.

The same runs on token agreement give a reference spread of \sarefagree{}, CI
\sarefagreeCI{}, which is why Table~\ref{tab:stagea} is reported on agreement.
This weakens our evidence and we say so plainly: agreement measures trajectory
divergence, and trajectory and outcome dissociate. It does not, however, suffer a
noise floor: concurrent work~\cite{anon-measurement} decodes twice at different
seeds over \seedN{} prompts and obtains \seedDetDiff{} agreement, bit-identical,
because the decoder is greedy and its randomness is consumed only by refresh
selection. Every agreement difference in Table~\ref{tab:stagea} is therefore
attributable to the policy, with nothing to subtract. A comparison that separates
on agreement and not at all on accuracy is suggestive, not conclusive. Why
accuracy-preserved evaluation cannot detect these differences is the subject of
concurrent work by the same authors~\cite{anon-measurement}; the identifiability
of the underlying staleness signal is the subject of
another~\cite{anon-aggregation}. Neither shares a result with this paper.

\section{Horizon, saturation, and layers}
\label{sec:horizon}

\paragraph{Predictiveness at the operational horizon decays with block length.}
Table~\ref{tab:sweep} sweeps block length over the full canonical prompt set at
every setting. Correlation at the block-finalisation horizon falls monotonically
as block length --- and hence mean dwell time --- grows: $0.570$ at block~16
($E=3.9$), $0.515$ at 32, $0.416$ at 64, $0.242$ at 128 ($E=35.0$). This is the
horizon effect, and it is what \S\ref{sec:confound} predicts if a longer window
dilutes signal-carried variance with accumulated drift.

\paragraph{Why the one-step series is not monotone.}
Correlation at the one-step horizon does \emph{not} decay with block length
($0.080$, $0.303$, $0.479$, $0.280$). The cause is that the pooled coefficient
mixes two populations. The one-step window runs from a token's first cached pass
to the following pass; at short blocks that window frequently straddles block
finalisation, so ``one step'' spans a regime change rather than intra-block
drift. The straddling fraction falls from \straddleLo{} at block~\straddleLoBlock{}
to \straddleHi{} at block~\straddleHiBlock{}, and the two subpopulations carry
opposite-signed correlations (at block~\straddleLoBlock{}, \rhoStraddleLo{} for
straddling tokens against \rhoWithinFirst{} for the rest).

Restricted to non-straddling tokens the coefficient is monotone decreasing,
\rhoWithinFirst{} to \rhoWithinLast{} (Table~\ref{tab:sweep}) --- the same
direction as the block-finalisation series. Both horizons therefore behave
consistently once the mixture is separated, and block~16's $0.080$ is not a
near-failed replication but a $26\%$ admixture of boundary-straddling tokens.
This is not label censoring: every decoded token receives a one-step label at
every block length (coverage $\ge$ \hasDoneCoverage{}), because the
end-of-generation passes supply the required forward.

One consequence for our own numbers: the headline one-step coefficient
$\rho=\rhoDone{}$ is itself a mixture, and the within-block value at the
canonical setting is \rhoWithinCanonical. We therefore retire \emph{retention},
the ratio of the two horizons, which earlier drafts reported: dividing a monotone
quantity by a non-monotone one is ill-conditioned, and the ratio reaches $7.16$ at
block~16 only because its denominator is near zero there.

\paragraph{Drift saturates.}
Fitting $D(E)$ non-parametrically, drift reaches $90\%$ of its plateau by
$E\approx\satE{}$ steps and is flat thereafter. This is the paper's one directly
actionable engineering recommendation: \emph{beyond a dwell window of roughly
\satE{} steps, staleness stops accumulating}, so extending block length past that
point buys no additional staleness risk --- and, symmetrically, refresh budgets
tuned for longer windows are being spent against a cost that has already
saturated.

\paragraph{Layer structure.}
Drift magnitude grows with depth, peaking around layers 20--24, corroborating the
depth-dependence reported independently by \textsc{Elastic-Cache}~\cite{elasticcache}.
Entropy's \emph{predictiveness} runs the other way: it is strongest in
early-middle layers ($\rho\approx0.62$ at layers 1--7) and decays to
$\approx0.47$ in the last third. Entropy is therefore most informative precisely
where there is least drift to predict, and weakest where the cache is most
volatile --- which is a caution for depth-aware refresh policies that allocate
budget by drift magnitude while gating it on a distributional signal.

\section{Cost and precision}
\label{sec:ladder}

\paragraph{Signal cost.}
Computing every tier-0 feature --- full-vocabulary entropy plus the entire
geometry family --- costs \overhead of a deployable step (\forwardms{}\,ms
forward) in unoptimised NumPy. Our harness separates signal cost from
instrumentation cost (hook capture and drift computation, which no deployed
method would pay) and reports both. How that figure compares against the costs
other methods disclose, and what those signals cost when reimplemented on
identical hardware, is the subject of concurrent work~\cite{anon-measurement};
we do not develop it here.

\paragraph{Precision.}
All experiments run on a single 12\,GB consumer GPU, which does not hold an 8B
model in bf16; we therefore report NF4 with an INT8 ladder. A per-token
comparison of drift labels across precisions is \emph{not} computable: the decode
trajectory diverges almost completely (\ladderTok{} token agreement,
\ladderStep{} same-crossing-step), so position $p$ holds a different token in
each run and the resulting $\rho\approx0.02$ measures divergence, not label
fidelity. What is preserved is what the claim needs: feature \emph{ordering} is
identical across precisions (max $|\Delta\rho|=\ladderMaxDelta$), the residual
test reproduces to within $0.002\,R^2$, and task accuracy is \ladderAccA{} versus
\ladderAccB{}. We therefore report rank statistics only and make no claims about
absolute drift magnitudes.

\section{Limitations}

Compute savings are skip rates, not wall-clock speedups (\S\ref{sec:policy}).
All results are one model family at two quantised precisions on one consumer
GPU; native-bf16 replication and a second 7B+ architecture are not run,
though the NF4/INT8 comparison in \S\ref{sec:confound} shows precision is not
what drives our gap from \textsc{EntropyCache}'s reported coefficient. The
coverage-over-ranking result is established across five refresh budgets from
$0.05$ to $0.5$ (\S\ref{sec:stagea}) within the policy family tested. It is not
established outside that family, nor at budgets below $0.05$, where so little
refresh is available that no schedule can keep any entry fresh. The
task-accuracy null is bounded, not zero. Our ground truth is value-vector
distance only, following \textsc{EntropyCache}; whether K and V drift together
rests in the literature on a single sampled figure~\cite{dtwocache}, and we
sidestep rather than settle it.

\paragraph{Analysis provenance.}
The Phase~0--4 protocol (replication, horizon extension, geometry ablation,
residual test, layer analysis) was specified before data collection. The
dwell-time control, the exposure-normalised labels, the dynamic and rotation
policies, and the coverage replay were all added \emph{after} inspecting initial
results, in response to patterns those results surfaced. We disclose this rather
than present the analysis as pre-planned.

\bibliographystyle{plain}
\bibliography{main}

\appendix
\section{Robustness tables}
\label{app:robust}

\begin{table}[H]
\centering\small
\caption{Label-choice robustness, all on the canonical run. Dropping the
constant-zero layer~0 moves $\rho$ by $<0.001$: adding a constant to a
layer-mean is a monotone rescaling and Spearman is invariant to it. Note that
\texttt{last\_third} yields the \emph{highest} retention; we report it and
retain \texttt{mean} as canonical rather than adopt the label that most
flatters our weakest axis.}
\label{tab:labels}
\begin{tabular}{llccc}
\toprule
Label & layers & $\rho$ one-step & $\rho$ block-final & retention \\
\midrule
\textbf{mean} & 0-31 & 0.303 & 0.515 & 1.70 \\
mean\_excl0 & 1-31 & 0.303 & 0.516 & 1.70 \\
early & 1-7 & 0.470 & 0.624 & 1.33 \\
mid & 8-23 & 0.318 & 0.523 & 1.65 \\
last\_third & 22-31 & 0.240 & 0.467 & 1.95 \\\bottomrule
\end{tabular}
\end{table}

\begin{table}[H]
\centering\small
\caption{Out-of-fold $R^2$ and AUROC, five-fold grouped by prompt. The gain is
at M1$\to$M2 and nowhere else. At the block-finalisation horizon the certainty
prior alone is near-useless, yet $d_i$ still adds on top of a model containing
it (P1$\to$P2); at the one-step horizon the ordering reverses.}
\label{tab:ablation}
\begin{tabular}{lccc}
\toprule
Model & $R^2$ one-step & $R^2$ block-final & AUROC block-final \\
\midrule
M0: entropy & 0.004 & 0.046 & 0.676 \\
M1: $+$ confidence, margin & 0.012 & 0.071 & 0.678 \\
M2: $+\,d_i$ & 0.023 & 0.103 & 0.731 \\
M3: $+\,N(r)$ & 0.041 & 0.107 & 0.714 \\
M4: $+\,U_{\mathrm{block}}$ & 0.041 & 0.107 & 0.715 \\
P0: certainty prior alone & 0.042 & 0.001 & 0.546 \\
P1: entropy $+$ prior & 0.071 & 0.089 & 0.666 \\
P2: entropy $+$ prior $+\,d_i$ & 0.075 & 0.111 & 0.714 \\
E1: entropy $+\,E$ & 0.003 & 0.133 & 0.711 \\
E2: M4 $+\,E$ & 0.041 & 0.198 & 0.751 \\\bottomrule
\end{tabular}
\end{table}

\begin{table}[H]
\centering\small
\caption{Policy experiment at refresh budget $0.5$ (\Npolicy{} prompts).
Agreement is token-level match with full recomputation; $\Delta$ is the paired
per-prompt difference against \texttt{random}, bootstrapped over prompts
($10^4$ resamples). The split falls along policy \emph{shape}, not signal
quality: every static-scoring policy loses to random, every time-varying policy
ties it.}
\label{tab:policy}
\begin{tabular}{llcl}
\toprule
Policy & shape & agreement & $\Delta$ vs \texttt{random} \\
\midrule
\texttt{rotate} & time-varying & 0.644 & +0.031 [-0.036, +0.099], $p$=0.37 \\
\texttt{oracle\_dynamic} & time-varying & 0.627 & +0.014 [-0.055, +0.081], $p$=0.70 \\
\texttt{random} & time-varying & 0.613 & -- \\
\texttt{d\_i\_rotate} & time-varying & 0.595 & -0.018 [-0.077, +0.038], $p$=0.55 \\
\texttt{entropy} & static & 0.454 & -0.160 [-0.229, -0.095], $p$=$<$0.0001 \\
\texttt{d\_i} & static & 0.444 & -0.169 [-0.239, -0.104], $p$=$<$0.0001 \\
\texttt{oracle\_static} & static & 0.437 & -0.176 [-0.242, -0.115], $p$=$<$0.0001 \\\bottomrule
\end{tabular}
\end{table}

\begin{table}[H]
\centering\small
\caption{Refresh-coverage replay (schedule replayed exactly from recorded
signals; no model calls). Starvation gap is the longest interval a cached entry
goes unrefreshed. All three static policies collapse to an \emph{identical}
starvation profile regardless of which signal they use --- for static scoring
the identity of the signal is irrelevant to coverage. Across policies,
starvation predicts agreement at $\rho=-0.88$.}
\label{tab:coverage}
\begin{tabular}{lcccc}
\toprule
Policy & mean gap & worst gap & Gini & agreement \\
\midrule
\texttt{rotate} & 1.84 & 2.2 & 0.433 & 0.644 \\
\texttt{d\_i\_rotate} & 1.87 & 5.6 & 0.428 & 0.595 \\
\texttt{random} & 4.40 & 12.4 & 0.436 & 0.613 \\
\texttt{entropy} & 17.55 & 67.0 & 0.564 & 0.454 \\
\texttt{d\_i} & 17.55 & 67.0 & 0.571 & 0.444 \\
\texttt{oracle\_static} & 17.55 & 67.0 & 0.560 & 0.437 \\\bottomrule
\end{tabular}
\end{table}

\begin{table}[H]
\centering\small
\caption{Block-length sweep, all \Nprompts{} prompts of the canonical set at each
setting. Correlation at the \emph{block-finalisation} horizon decays
monotonically as block length --- and hence dwell time --- grows. Correlation at
the one-step horizon does not: it peaks at block~64. The ratio of the two
(\emph{retention}) is therefore ill-conditioned and we report it only for
continuity with earlier drafts; the monotone quantity is $\rho$ at the horizon
that matters. With \sweepNpts{} points we report the trend, not a rank
correlation.}
\label{tab:sweep}
\begin{tabular}{cccccc}
\toprule
block & mean dwell $E$ & straddle frac & $\rho$ 1-step pooled & $\rho$ 1-step within & $\rho$ block-final \\
\midrule
16 & 3.9 & 0.261 & 0.080 & 0.381 & 0.570 \\
32 & 8.3 & 0.172 & 0.303 & 0.373 & 0.515 \\
64 & 16.6 & 0.117 & 0.479 & 0.332 & 0.416 \\
128 & 35.0 & 0.019 & 0.280 & 0.278 & 0.242 \\\bottomrule
\end{tabular}
\end{table}

\section{Reproducibility and harness notes}
\label{app:repro}
The harness, prompt set (content-hashed), all CSVs and analysis code are
released. Every number in this paper is generated from those CSVs by a single
script; none is transcribed by hand. Three harness bugs are worth recording,
since each would have produced a plausible-looking wrong result. Crossed tokens
were initially never enqueued for drift bookkeeping, so the first run silently
produced no labels at all. A block's KV was stored from the step \emph{before}
its last tokens crossed, so the cache never reflected the block's own finalised
content. And in an early policy run every cached policy including static freeze
showed $\approx0.15$ agreement, because the prompt is cacheable from step one and
its store rows were never written, leaving the model attending to
zero-initialised K/V --- uncaught, that would have been reported as ``caching
destroys accuracy''.

\section{Use of large language models}
\label{app:llm}
An LLM was used substantially throughout: as an editorial critic (finding
internal inconsistencies, stale numbers and overclaims), to draft and revise
prose, and to write the experiment and analysis scripts under the authors'
direction. It proposed analyses that changed the conclusions --- the dwell-time
decomposition in Table~\ref{tab:confound} and the static/dynamic oracle sweep in
Table~\ref{tab:policy} among them --- and surfaced related work for verification.
Measurements come from the harness of App.~\ref{app:repro} and are traceable to
its logs; the authors set the experimental design, verified every reported number
against those logs, made the framing and claim decisions, and take full
responsibility for all content, including any errors.

\end{document}